\documentclass[letterpaper]{article} % DO NOT CHANGE THIS
\usepackage[preprint]{aaai2027}  % arXiv Accepted Version
\usepackage[hyphens]{url}  % DO NOT CHANGE THIS
\usepackage{graphicx} % DO NOT CHANGE THIS
\usepackage{natbib}  % DO NOT CHANGE THIS AND DO NOT ADD ANY OPTIONS TO IT
\usepackage{caption} % DO NOT CHANGE THIS AND DO NOT ADD ANY OPTIONS TO IT
\usepackage{amsmath,amssymb}
\usepackage{booktabs}
\title{Are the Judges Really Listening?\\Causal Acoustic Grounding for Reliable Long-Audio Evaluation}
\author{
    Zekai Sun,
    Huanjie Wang,
    Yuhua Wen,
    Keqi Chen,
    Huijun Lian,
    Yingming Gao,
    Ya Li\corresponding
}
\affiliations{
    Beijing University of Posts and Telecommunications\\
    \{sunzekai, wanghuanjie, yuhuawen, ckqqqq, lianhuijunlybl, yingming.gao, yli01\}@bupt.edu.cn
}

\begin{document}
\maketitle

\begin{abstract}
Recent audio-language models show strong performance on long-form audio tasks, and large language model (LLM)-based judges are widely used to evaluate such benchmarks. However, a subtle but critical flaw undermines the reliability of this evaluation pipeline: as generated text lengthens, both generator and judge models become increasingly reliant on language-model priors while gradually detaching from the actual audio content, thus producing untrustworthy evaluation results. To address this issue, we propose the Causal Acoustic Grounding (CAG) Loop, a closed-loop framework that enforces acoustic grounding on both the generation and evaluation sides. During generation, CAG employs a dual-stream suppression decoding strategy that adaptively attenuates the dominance of text priors when acoustic influence weakens. During evaluation, we devise a confidence metric to quantify the reliability of judge models by examining whether their outputs change correspondingly with semantic perturbations in audio signals. These metric scores are then converted into weights on the leaderboard, down-weighting judges that lack authentic audio perception. Experiments demonstrate that reliable long-audio evaluation requires both the generation and evaluation sides to be grounded in acoustic signals. The CAG loop effectively mitigates language prior reliance during generation, identifies judge models with insufficient acoustic grounding, and improves ranking stability under unreliable evaluation conditions. Furthermore, it provides a general framework for constructing long-form audio benchmarks that reflect genuine audio capabilities.
\end{abstract}

\section{Introduction}

\begin{figure}[!t]
\centering
\includegraphics[width=0.84\columnwidth,keepaspectratio]{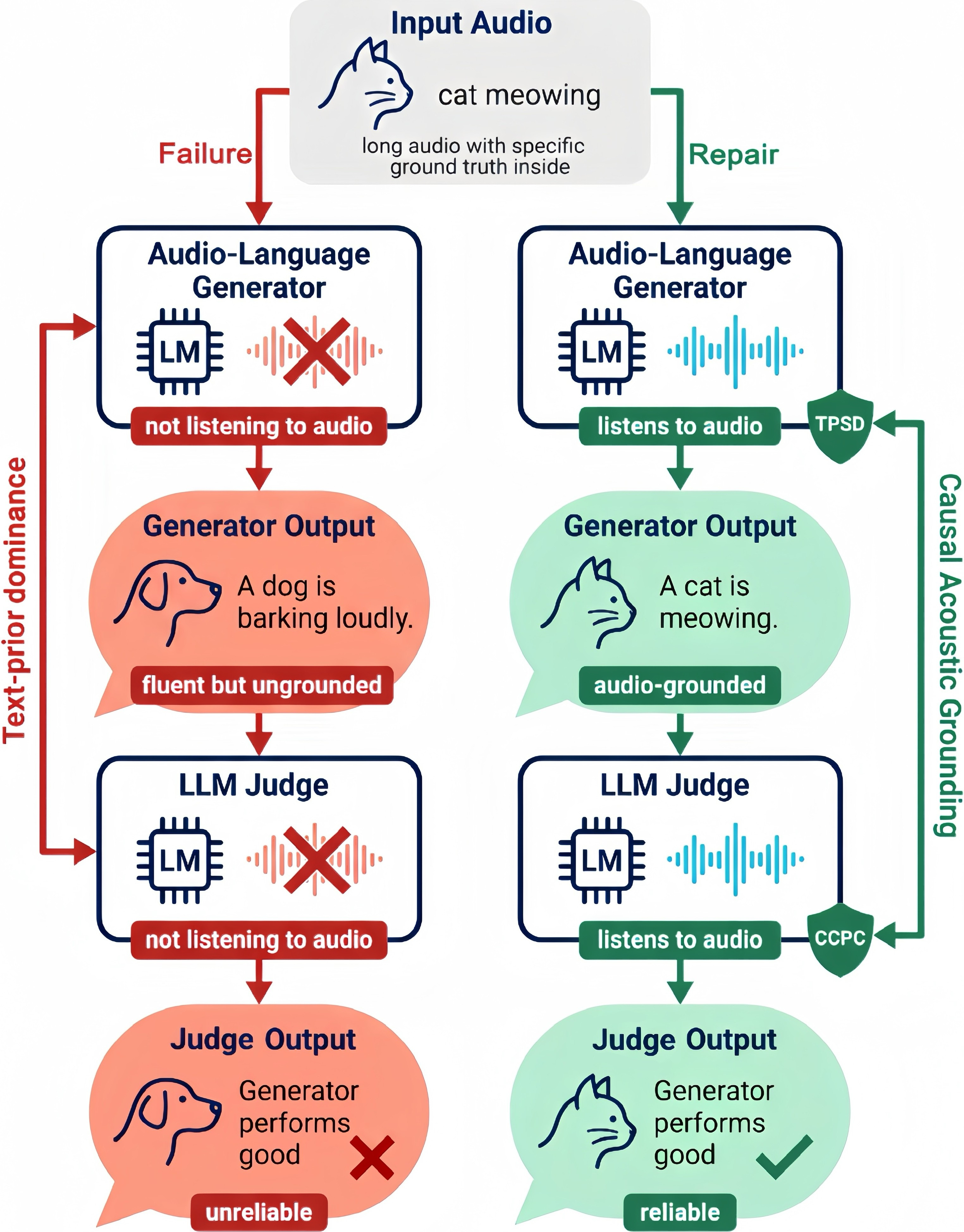}
\caption{Text-prior dominance affects both the generator and the judge, ultimately leading to unreliable judge output. Causal Acoustic Grounding uses TPSD and CCPC to intervene in generation, audit judges, and reweight final scores.}
\label{fig:intro-story}
\end{figure}

Recent advances in audio-language models (ALMs) have extended their capabilities from short-form speech recognition to open-ended reasoning over long recordings, producing coherent summaries, explanations, and decisions. In parallel, evaluation pipelines have matured into a generator--judge--leaderboard paradigm~\citep{liu-etal-2023-g,zheng2023judging,chan2024chateval,sakshi2025mmau,yang2024airbench}: an audio-language generator listens and answers, an ALM judge scores the responses, and a public leaderboard aggregates the scores. Together, increasingly capable generators and scalable large language model (LLM) judges appear to make reliable long-audio benchmarking practical.

However, this progress conceals a critical flaw: generators may produce fluent, coherent outputs but gradually omit key evidence or fill gaps with plausible commonsense, yielding hallucinations. Meanwhile, LLM judges may prioritize their prior knowledge over audio evidence, favoring surface quality and thus producing unreliable scores~\citep{zhang2020bertscore}. Moreover, if all judges miss the same evidence, confidence and consistency metrics cannot rectify this. Hence, current leaderboards may appear stable but actually rank a superficially polished system that barely utilizes audio above one that genuinely understands it. The central conflict is that the generator and the judge can exploit the same text-prior shortcut. As generation proceeds, the model's text prior can overwhelm acoustic evidence, biasing outputs toward audio-agnostic response. We call this drift \emph{Text-Prior Domination (TPD)}. Figure~\ref{fig:intro-story} depicts this loop: the generator fabricates a fluent but ungrounded answer without attending to audio, while an audio-oblivious judge approves it; their consensus, aggregated into ranking gains, constitutes a hidden coupling failure. The main problem is not hallucination or judge bias alone, but a pipeline that systematically rewards their interaction.

We address both sides of this conflict with \textbf{Causal Acoustic Grounding (CAG)}, illustrated by the right half of Figure~\ref{fig:intro-story}. During generation, Text-Prior Suppression Decoding (TPSD) contrasts the audio-conditioned next-token distribution with an audio-ablated shadow and suppresses the text prior only when acoustic dependence weakens~\citep{li-etal-2023-contrastive}. During evaluation, Counterfactual Causal Perturbation Confidence (CCPC) audits whether a judge changes its score under segment masking while remaining stable under 20 dB noise controls. Reliability-aware aggregation then gives greater influence to judges that pass this causal audit. Together, these components follow a simple rule: decisions should change when acoustic meaning changes, but should remain stable when meaning is preserved.

Our main contributions are as follows:
\begin{itemize}
\item We identify the shared detachment of generators and judges from acoustic evidence as a pipeline-level failure, and formalize it as TPD. As generation proceeds, audio-conditioned and audio-ablated predictions become progressively less distinguishable. Multiple controlled experiments further show that the TPD association persists beyond language fluency and surface repetition.
\item We propose CAG, a unified framework that integrates three complementary mechanisms: (i) generation-side correction via TPSD, (ii) selective judge auditing through CCPC, and (iii) reliability-aware score aggregation. This design addresses the shared shortcut without treating every fluent continuation or every judge with audio access as reliable.
\item We validate the entire causal chain across a wide range of long-audio settings, model architectures, heterogeneous judge panels, human anchor assessments, and system-ranking experiments. Crucially, CCPC-based weighting supports ranking robustness in the audited heterogeneous panel, while fixed-weight transfer provides complementary transfer evidence.
\end{itemize}

\begin{figure*}[t]
\centering
\includegraphics[width=0.76\textwidth]{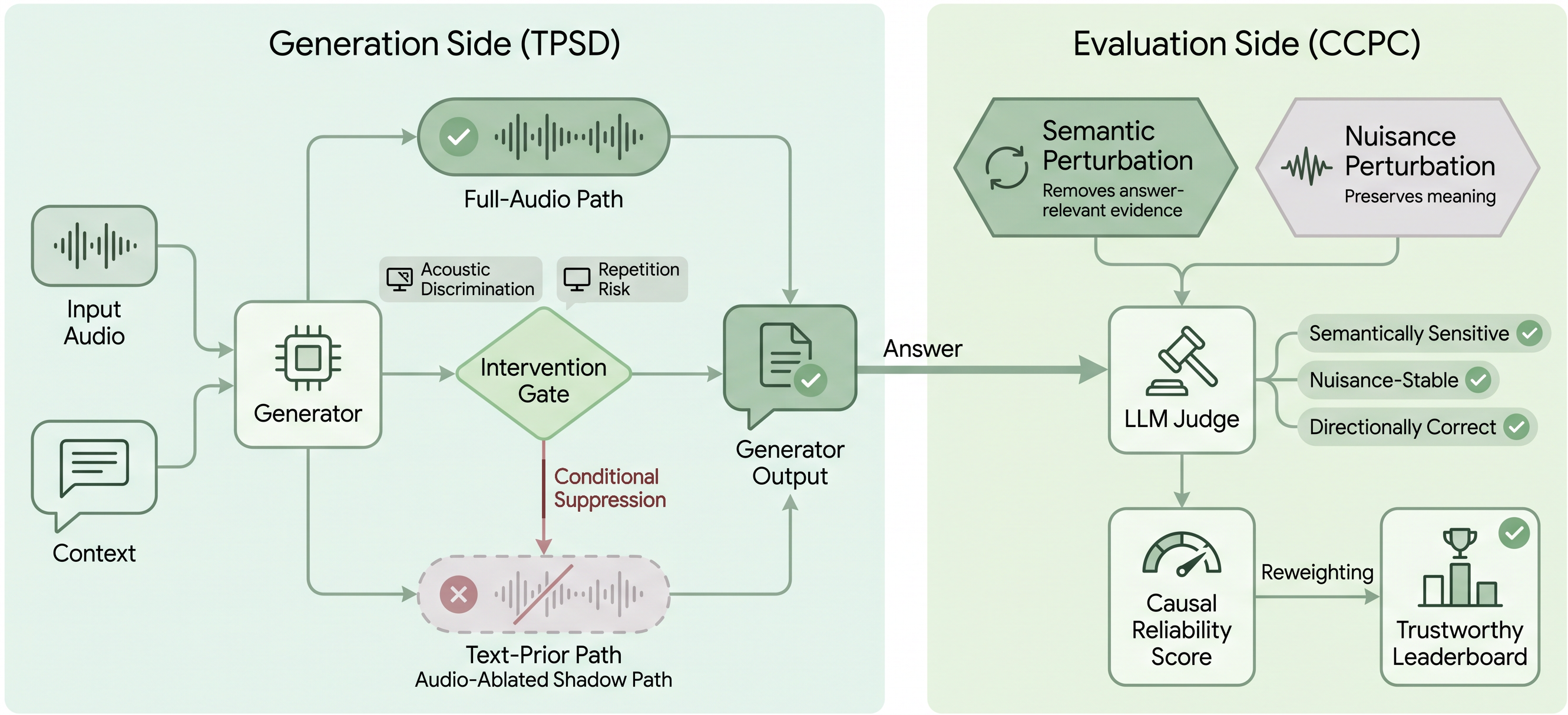}
\caption{Overview of the proposed workflow. Text-Prior Suppression Decoding (TPSD) conditionally suppresses the text-prior path when acoustic dependence weakens. Counterfactual Causal Perturbation Confidence (CCPC) measures each judge's response to segment-mask and noise-control perturbations, then uses the audit-derived reliability scores to reweight judge outputs and produce the reweighted leaderboard.}
\label{fig:cag}
\end{figure*}

\section{Related Work}

As ALMs advance on long-audio tasks, LLM-based judging frameworks have been widely adopted to evaluate their increasingly complex outputs~\citep{li-etal-2025-generation}. Moving beyond string matching, these frameworks enable more accurate semantic assessment of open-ended responses. From generation to evaluation, this research follows a progressive technical pipeline. Long-audio modeling and reasoning establish the ability to understand extended acoustic contexts, audio-grounded generation and decoding keep responses tied to acoustic evidence, LLM-based evaluation converts complex answers into scalable semantic scores, and judge reliability auditing determines whether those scores are themselves supported by the audio. Together, these directions form an end-to-end paradigm of understanding audio, generating from audio, evaluating the generation, and validating the judge.

\paragraph{Long-Audio Modeling and Reasoning}
Long-audio modeling has progressed from transcription to unified acoustic reasoning. Whisper~\citep{radford2023whisper} provided a robust recognition front end, AudioPaLM~\citep{rubenstein2023audiopalm} connected speech with language reasoning, and LTU-AS~\citep{gong2023jointaudiospeechunderstanding} unified speech and non-speech understanding. SALMONN~\citep{tang2024salmonn} and Qwen2-Audio~\citep{chu2024qwen2audio} then expanded instruction-following across acoustic inputs, while Audio Flamingo 2~\citep{ghosh2025audioflamingo2} and Qwen2.5-Omni~\citep{xu2025qwen25omnitechnicalreport} extended long-context reasoning. This progress demonstrates capable generation without showing whether acoustic evidence persists, motivating grounded decoding.

\paragraph{Audio-Grounded Generation and Decoding}
Grounded decoding addresses models that bypass their input modality. \citet{goyal2017making} and \citet{agrawal2018dont} exposed visual-language shortcuts, while CLAP~\citep{elizalde2023clap} showed that strong audio-text representations do not guarantee downstream audio use. \citet{holtzman2020curious} connected high-probability continuation with degenerate text. SimCTG~\citep{su2022contrastive}, Contrastive Decoding~\citep{li-etal-2023-contrastive}, DoLa~\citep{chuang2024dola}, and Context-Aware Decoding~\citep{shi2024trusting} subsequently contrasted representations, distributions, layers or evidence to expose undesirable priors. They motivate TPSD but neither conditionally track an audio-ablated path nor test whether judges reward grounding.

\paragraph{LLM-Based Evaluation of Open-Ended Audio Tasks}
This field has achieved great development in recent years and is gradually expanding into audio evaluation. BERTScore~\citep{zhang2020bertscore} improved semantic matching but cannot establish that audio caused an answer. G-Eval~\citep{liu-etal-2023-g} introduced rubric-based scoring, MT-Bench~\citep{zheng2023judging} popularized pairwise judging, and JudgeLM~\citep{zhu2023judgelm} trained dedicated judges. Prometheus~\citep{kim2024prometheus} added explicit evaluation criteria, ChatEval~\citep{chan2024chateval} introduced multi-agent deliberation, and Length-Controlled AlpacaEval~\citep{dubois2024lengthcontrolled} addressed verbosity bias. Dynamic-SUPERB~\citep{huang2024dynamic} broadens audio tasks, AIR-Bench~\citep{yang2024airbench} evaluates conversation, and MMAU~\citep{sakshi2025mmau} targets expert reasoning. However, these benchmarks enable open-ended comparison but cannot verify the acoustic source of answers.

\paragraph{Reliability Auditing of LLM Judges}
This task asks whether a judge is reliable rather than merely capable. MT-Bench~\citep{zheng2023judging} documented position effects, \citet{wang2024large} analyzed systematic preferences, and Length-Controlled AlpacaEval~\citep{dubois2024lengthcontrolled} isolated length bias. Self-Consistency~\citep{wang2023selfconsistency} improves stability, while FActScore~\citep{min2023factscore} checks factual claims; neither proves use of the source modality. \citet{pearl2009causality} and \citet{peters2017elements} motivate intervention-based auditing. For audio judges, semantic sensitivity is insufficient if nuisance noise causes the same response. Auditing must separate these effects, validate them against human grounding judgments, and inform aggregation.

A comprehensive review of all relevant studies reveals that prior work only optimized individual components while leaving their coupling untested. Current studies generally presume that audio models can faithfully restore recorded content, decoding methods assume grounded outputs will be rewarded, and judges often treat text as sufficient evidence. When generator and judge share a text-prior shortcut, an ungrounded answer can earn a stable high score and leaderboard advantage. As fluency increases, this failure becomes harder to detect. Therefore, in the evaluation tasks for long-audio models, a reliable evaluation must preserve acoustic dependence in generation, audit it in judging, and carry reliability into aggregation. CAG is the solution proposed to address this pipeline-wide problem.

\section{Method}
Causal Acoustic Grounding links three causal dependencies: generation must remain audio-dependent, judge scores must respond to acoustic meaning rather than incidental waveform changes, and rankings must favor judges that demonstrate this dependence. Figure~\ref{fig:cag} summarizes the architecture. TPSD protects generation, CCPC audits evaluation, and audit-derived reliability carries this evidence into ranking. Although the stages use different observations, they share one rule: decisions should change when acoustic meaning changes and remain stable otherwise.

\subsection{Text-Prior Domination}

Before introducing CAG, we first clarify how the coupled failure can be observed. On the generation side, we keep the text prefix fixed and compare the predictions with and without acoustic features. If the two predictions become increasingly similar, the model is gradually replacing acoustic evidence with its text prior. This process is what we refer to as \emph{Text-Prior Domination}, which is the failure targeted by TPSD. On the evaluation side, we compare a judge's response to semantic evidence removal and meaning-preserving perturbations, which provides the basis for CCPC.

For audio $A$, context $X$, and text prefix $y_{<t}$, we define
\begin{equation}
\begin{aligned}
p_F^t&=p(\cdot\mid A,X,y_{<t}), \\
p_T^t&=p(\cdot\mid\varnothing,X,y_{<t}),\\
D_t&=\mathrm{JS}\!\left(p_F^t\,\|\,p_T^t\right).
\end{aligned}
\end{equation}
Here, $p_F^t$ is the full-audio prediction and $p_T^t$ is the audio-ablated text-prior prediction. $D_t$ is the Jensen--Shannon (JS) divergence monitored during generation; a decline indicates that the full-audio and audio-ablated next-token distributions are becoming closer along the current prefix. We use horizon decay to measure this trend and content-channel analysis to distinguish it from ordinary repetition risk $R_t$.

The evaluation-side failure requires a different observation. For answer $Y$ and judge $J$, let $s_0=J(A,X,Y)$. A segment-mask perturbation $\tilde A_C$ removes selected acoustic segments, whereas a noise-control perturbation $\tilde A_N$ adds 20 dB noise. A grounded judge should change its score under $\tilde A_C$ but stay stable under $\tilde A_N$. CCPC contrasts these responses and checks their direction, thereby distinguishing reliable judges from audio-insensitive, nuisance-reactive, or wrong-direction judges.

Therefore, TPSD's objective can be summarized as increasing $D_t$ when acoustic discrimination begins to collapse, and CCPC aims to maximize the gap between correctly directed segment-mask and noise-control responses.

\subsection{Text-Prior Suppression Decoding}

TPSD contrasts the full-audio path with an audio-ablated shadow that exposes text-prior continuation. At step $t$, it monitors acoustic discrimination $D_t$ and local 4-gram repetition risk $R_t$. The original prediction is retained while the paths remain distinguishable; when the pre-emptive gate detects weakened separation before repetition dominates, the shadow path is suppressed.

Let $V$ denote the vocabulary and $z_F^t,z_T^t\in\mathbb{R}^{|V|}$ the full-audio and shadow logits. The intervention is defined as
\begin{equation}
\begin{aligned}
g_t &= \sigma\!\left(a(\tau_D-D_t)+b(\tau_R-R_t)\right),\\
\lambda_t &= \lambda_{\max}g_t,\qquad
\tilde z_t=z_F^t-\lambda_t\left(m\odot z_T^t\right).
\end{aligned}
\end{equation}
Here, $\sigma$ is the sigmoid function and $g_t\in[0,1]$ is the intervention gate. The thresholds $\tau_D$ and $\tau_R$ set reference levels for acoustic discrimination and repetition risk, while $a$ and $b$ control the gate's sensitivity to these signals. The effective suppression strength is $\lambda_t$, bounded by the maximum value $\lambda_{\max}$. The binary mask $m$ is zero for protected special or control tokens and one for suppressible tokens, and $\odot$ denotes element-wise multiplication. Finally, $\tilde z_t$ is the corrected logit vector used for next-token decoding, softmax over the original logits is used only to compute $D_t$.

TPSD restores separation only when the additive pre-emptive gate is large: increasing $g_t$ strengthens suppression, whereas $g_t\approx0$ preserves full-audio decoding. It is therefore a conditional stabilizer for detectable takeover, not a general hallucination remedy. Separate decoding states refresh the shadow path every step in our setting ($k=1$); with larger intervals, repetition can trigger an earlier refresh.

\subsection{Counterfactual Causal Perturbation Confidence}

CCPC evaluates whether a judge's score is causally grounded in acoustic meaning rather than textual plausibility or general input sensitivity~\citep{zheng2023judging,wang2024large}. Its central idea is to compare two intervention responses. Masking seeded acoustic segments should change the score in the expected direction, whereas a 20 dB noise control should have little effect. A reliable judge must therefore be semantically sensitive, nuisance-stable, and directionally correct.

For item $i$, let $A_i$, $X_i$, and $Y_i$ denote the audio, evaluation context, and candidate answer. The score assigned by judge $j$ to perturbed audio $\tilde A$ is $s_{ij}(\tilde A)=J_j(\tilde A,X_i,Y_i)$. Segment-mask perturbations $\mathcal C_i$ apply seeded equal-duration segment masks, while nuisance perturbations $\mathcal N_i$ alter the waveform without changing its intended meaning. CCPC measures the excess response to segment-mask perturbations and supplements it with a signed semantic effect:
\begin{equation}
\begin{aligned}
\mathrm{CCPC}_j
&=
\mathbb E_i\!\left[
\mathrm{Var}_{\tilde A\sim\mathcal C_i}s_{ij}(\tilde A)
-\gamma\,\mathrm{Var}_{\tilde A\sim\mathcal N_i}s_{ij}(\tilde A)
\right],\\
\Delta_j^{\downarrow}
&=
\mathbb E_{i,\tilde A\sim\mathcal C_i}
\!\left[s_{ij}(A_i)-s_{ij}(\tilde A)\right].
\end{aligned}
\end{equation}
Here, $\mathrm{CCPC}_j$ is the selective grounding score of judge $j$, and $\gamma$ controls the penalty assigned to nuisance responsiveness. The first variance measures sensitivity to segment masking, while the second measures instability under 20 dB noise controls. The signed effect $\Delta_j^{\downarrow}$ verifies direction: it is positive only when segment masking lowers the judge's score.

CCPC aims to identify judges that respond more strongly, and in the correct direction, to segment masking than to 20 dB noise controls. Reliable judges therefore require both $\mathrm{CCPC}_j>0$ and $\Delta_j^{\downarrow}>0$: audio-insensitive judges lack a segment-mask response, nuisance-reactive judges are reduced by the subtraction term, and wrong-direction judges fail the signed check. This interpretation assumes that segment masks remove relevant evidence more often than 20 dB noise controls change task meaning; CCPC thus measures selective perturbation response rather than general reasoning ability or overall evaluation correctness.

\subsection{Leaderboard Reweighting}

To reduce the influence of acoustically unreliable judges, we convert CCPC into audit-derived reliability scores. A judge receives positive weight only if it exhibits positive acoustic selectivity and a statistically supported segment-mask response:
\begin{equation}
\begin{aligned}
q_j &= [\mathrm{CCPC}_j]_+\,
\mathbf{1}\!\left[\mathrm{LCB}_{95}
(\Delta_j^{\downarrow})>0\right],\\
w_j &= \frac{q_j}{\sum_{j'}q_{j'}},
\qquad
\bar S_k=\frac{1}{|\mathcal I|}
\sum_{i\in\mathcal I}\sum_j w_j s_{jki},\\
\pi &= \operatorname{argsort}^{\downarrow}_k(\bar S_k).
\end{aligned}
\end{equation}
Here, $s_{jki}$ is the score assigned by judge $j$ to system $k$ on item $i$, and $\bar S_k$ is the weighted score of system $k$. The ranking $\pi$ orders all systems by these scores. If all $q_j$ are zero, equal weighting is used. The weights are estimated on a separate audit split and frozen before leaderboard evaluation, preventing testset information from entering the aggregation.

In summary, CAG closes the loop by connecting two causal operations in a unified workflow: TPSD preserves acoustic dependence during generation, while CCPC verifies acoustic dependence during evaluation and propagates the resulting reliability into ranking. Consequently, both the model output and its influence on the leaderboard remain traceable to the audio input.

\section{Experiments}\label{sec:experiments}
Experiments follow CAG from diagnostic traces to system ranking. The first three subsections validate TPD, TPSD, and CCPC as intermediate mechanisms. The final leaderboard study is the primary end-to-end test: whether audit-only reliability transfers to unseen data.

\subsection{Experimental Setup}
We use final-turn English Audio MultiChallenge (AudioMC)~\citep{gosai-etal-2026-audio} and Mandarin AISHELL-4~\citep{fu21b_interspeech} items as mono 16-kHz waveforms. Qwen2.5-Omni-7B~\citep{xu2025qwen25omnitechnicalreport} is the primary generator. Qwen3-Omni-30B-A3B~\citep{yang2025qwen3} and a Whisper-tiny~\citep{radford2023whisper}--Qwen3-1.7B cascade test transfer. Local decoding runs in fp16 on four NVIDIA H20 GPUs. Remote generation and judging use temperature 0.

We report long-horizon repetition rate (LRR; repeated 4-gram mass)~\citep{welleck2020neural}, Distinct-3 (Dist-3; unique trigram ratio)~\citep{li-etal-2016-diversity}, temporal coverage (TC; rubric-keyword-group coverage used as a proxy rather than a localization score)~\citep{pmlr-v267-park25k}, and acoustic counterfactual gap (ACG; one minus token-set Jaccard similarity between full-audio and ablated outputs)~\citep{jaccard1901etude}. TC and ACG are ours. Leaderboards use Kendall $\tau$~\citep{kendall1938new} against a disjoint model-consensus reference and Spearman $\rho$~\citep{spearman1904proof} as a global-rank check. Unless noted, confidence intervals (CIs) use 2,000 paired item-bootstrap resamples~\citep{efron1979bootstrap} with seed 2026 and shared resampled indices. Missing cells are not imputed.

\subsection{Generation-Side Diagnosis: TPD}
TPD requires the full-audio and audio-ablated next-token distributions to lose distinction with horizon. Because $D_t$ needs both distributions, we log dual-stream TPSD runs while conditioning both streams on the same generated prefix, isolating the audio intervention.

The diagnostic combines Qwen2.5-Omni traces from 16 AudioMC items (512-token cap, four decoder settings) and six AISHELL-4 items (256-token cap, nine settings), plus two 32-item AudioMC cascade runs (512-token cap, two settings each). Two stress runs averaging about 15 tokens are omitted from the long-horizon summary. For each remaining model--setting pair, we pool $D_t$ and repetition risk $R_t$ into eight normalized-position bins, then report the correlation of bin index with mean $D_t$ and the fractional first-to-last-bin drop.

Table~\ref{tab:tpd_evidence} separates horizon evidence from content and low-repetition controls. The first two rows test position-wise decline and its endpoint agreement. The final rows test association with open-class emission and persistence at low repetition. Agreement across model, language, and horizon settings despite matched-prefix controls is consistent with TPD rather than estimating its prevalence during ordinary generation.

\begin{table}[t]
\centering
{\small
\setlength{\tabcolsep}{1mm}
\begin{tabular}{@{}lcl@{}}
\toprule
Test & Scope & Result \\
\midrule
Horizon trend & 17 retained & all negative; mean $\rho=-0.908$ \\
Endpoint drop & 17 retained & mean $D_t$ drop: 92\% \\
Content link & 9 settings & positive: 9/9 \\
Low-$R_t$ control & 9 settings & positive: 8/9 \\
\bottomrule
\end{tabular}
}
\caption{Next-token acoustic-dependence diagnostics over eight bins per model--setting trace. Content link relates $D_t$ to open-class emission; the final rows use nine English settings.}
\label{tab:tpd_evidence}
\end{table}

\subsection{Generation-Side Intervention: TPSD}
We next test whether TPSD reduces repetition while preserving coverage and audio dependence. Vanilla is standard full-audio greedy decoding without method-specific logit correction~\citep{holtzman2020curious}. Decoding by Contrasting Layers (DoLa) contrasts layers~\citep{chuang2024dola}, while Context-Aware Decoding (CAD) uses a fixed full-versus-ablated audio contrast~\citep{shi2024trusting}.

We decode 64 held-out AudioMC items, disjoint from 50 pilot items, with Vanilla, TPSD, DoLa, and CAD. All share the prompt, checkpoint, greedy policy, and 192-token cap. TPSD is fixed on the pilot split, DoLa and CAD follow their cited implementations, and nothing is tuned on held-out items. Every method shares the same ablated ACG reference. Contrasts are TPSD minus the named baseline. Pre-specified criteria favor lower LRR and higher TC while requiring ACG non-inferiority within 0.05.

\begin{table*}[!t]
\centering
{
\begin{tabular*}{\textwidth}{@{\extracolsep{\fill}}lcccc@{}}
\toprule
Method or contrast & LRR$\downarrow$ & Dist-3$\uparrow$ & TC$\uparrow$ & ACG$\uparrow$ \\
\midrule
Vanilla & 0.016$\pm$0.054 & 0.980$\pm$0.049 & 0.238$\pm$0.220 & 0.716$\pm$0.234 \\
\textbf{TPSD} & \textbf{0.008$\pm$0.020} & \textbf{0.984$\pm$0.030} & \textbf{0.260$\pm$0.217} & 0.786$\pm$0.172 \\
DoLa & 0.049$\pm$0.153 & 0.956$\pm$0.111 & 0.207$\pm$0.184 & \textbf{0.817$\pm$0.111} \\
CAD & 0.018$\pm$0.053 & 0.979$\pm$0.050 & 0.242$\pm$0.205 & 0.795$\pm$0.176 \\
\midrule
TPSD $-$ Vanilla & $-0.008$ [$-0.020$,0.002] & 0.004 [$-0.004$,0.013] & 0.021 [$-0.012$,0.055] & \textbf{0.070 [0.033,0.111]} \\
TPSD $-$ DoLa & \textbf{$\mathbf{-}$0.042 [$\mathbf{-}$0.080,$\mathbf{-}$0.011]} & \textbf{0.028 [0.007,0.055]} & \textbf{0.053 [0.006,0.104]} & $-0.032$ [$-0.071$,0.004] \\
TPSD $-$ CAD & $-0.010$ [$-0.025$,0.003] & 0.006 [$-0.004$,0.018] & 0.018 [$-0.023$,0.057] & $-0.009$ [$-0.035$,0.019] \\
\bottomrule
\end{tabular*}
}
\caption{Held-out TPSD evaluation on 64 paired items. Values are mean$\pm$standard deviation; contrasts have 95\% bootstrap CIs. Bold marks a best mean or CI excluding zero. Joint metrics prevent lower repetition alone from being treated as success.}
\label{tab:tpsd_main}
\end{table*}

Table~\ref{tab:tpsd_main} separates directional consistency from statistical resolution. Relative to Vanilla, TPSD moves every metric in the desired direction and produces a resolved ACG gain, while the LRR and TC intervals still include zero. Relative to DoLa, it resolves gains in LRR, Dist-3, and TC. No TPSD--CAD contrast is resolved. This pattern supports stronger audio-conditioned output dependence without overstating a universal decoding advantage.

The unresolved LRR effect reflects a floor: 86\% of Vanilla outputs contain no repeated 4-gram, and raising the token cap to 512 changes only one output. In an exploratory forced-length control, end-of-sequence (EOS) emission is suppressed until 192 or 384 tokens for every arm. Pooled TPSD then reduces LRR relative to Vanilla by 0.045 (95\% CI [0.011, 0.080]) while improving Dist-3 and ACG. Audio-masking and prompt-paraphrase controls preserve acoustic responsiveness. Transfer to Qwen3-Omni preserves the repetition and ACG gains but not TC, locating the strongest evidence where the TPD signal is observable but generation has not collapsed. Together, these controls rule out early stopping, prompt templating, and weakened audio sensitivity, making the gain consistent with conditional suppression during genuine long-form degeneration.

\subsection{Evaluation-Side Reliability Audit: CCPC}
Raw score change does not show that a judge reacted to segment masking in the correct direction. We therefore separate a sensitivity probe from the held-out audit that supplies leaderboard weights.

\begin{figure}[t]
\centering
\includegraphics[width=0.92\columnwidth]{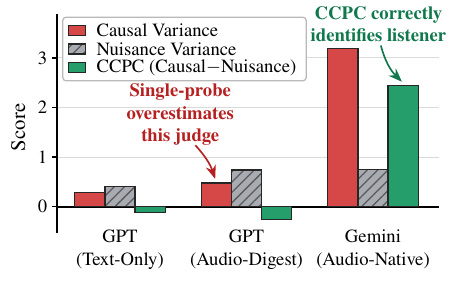}
\caption{Raw sensitivity is insufficient. Mask-only variance overestimates a nuisance-reactive summary-feature judge. Nuisance perturbation isolates selective acoustic dependence.}
\label{fig:probe}
\end{figure}

We begin with a controlled sensitivity probe. Figure~\ref{fig:probe} uses eight Qwen2.5-Omni AudioMC answers and six judge variants. Each judge scores clean audio, four masks that silence three of eight segments, and four 20-decibel noise variants. A controlled audio-digest judge receives summary features rather than the waveform and reacts to both interventions. Mask-only variance therefore overstates its reliability, whereas nuisance perturbation removes the false positive.

After excluding prior items, seed 2026 splits 80 additional AudioMC examples into 30 audit and 50 evaluation items. An independent Qwen3.5-Omni-Plus service supplies audit answers and belongs to neither the 10-judge panel nor the system pool. The panel has three direct-audio judges, two automatic speech recognition (ASR) transcript judges, one eight-bin digest of root-mean-square energy and zero-crossing rate, and four text-only judges. Each scores one clean, two seeded 3-of-8 segment-mask, and two seeded 20 dB noise variants (zero-mean white Gaussian noise added pre-encoding to 16-kHz waveform $x$, variance $(\mathrm{mean}(x^2)+10^{-12})/100$) recomputed from the intervened waveform, returning score, confidence, evidence, and rationale.

Table~\ref{tab:ccpc_audit} reports CCPC and $\Delta_\downarrow$, the clean score minus the mean segment-masked score. Its one-sided 95\% lower confidence bound (LCB) tests whether masking reliably lowers the rating. Positive weight requires CCPC and LCB above zero. One missing ASR+GLM-5.2 call leaves $n=29$ without imputation.

\begin{table}[t]
\centering
{\small
\setlength{\tabcolsep}{0.35mm}
\begin{tabular*}{\columnwidth}{@{\extracolsep{\fill}}lrrrr@{}}
\toprule
Judge & CCPC & $\Delta_\downarrow$ & LCB & $w_j$ \\
\midrule
\textbf{Gemini-3.1-P} & \textbf{2.340} & \textbf{0.842} & \textbf{0.133} & \textbf{0.755} \\
Gemini-2.5-P & 2.142 & $-0.617$ & $-1.550$ & 0.000 \\
Gemini-3-P & 3.948 & 0.000 & $-0.967$ & 0.000 \\
\textbf{ASR+GPT-4.1} & \textbf{0.758} & \textbf{0.833} & \textbf{0.267} & \textbf{0.245} \\
ASR+GLM-5.2 & 2.662 & 0.569 & $-0.466$ & 0.000 \\
Digest+GPT-5.5 & $-0.054$ & $-0.200$ & $-0.467$ & 0.000 \\
GPT-4.1 (text) & 0.027 & 0.175 & $-0.050$ & 0.000 \\
\bottomrule
\end{tabular*}
}
\caption{Audit of 10 judges. P means Pro. Rows 1--3 are direct and rows 4--6 indirect. The final row has the largest text-only LCB; all four text-only judges have zero weight. Positive weight requires CCPC and LCB above zero. Each judge uses 30 items except ASR+GLM-5.2 ($n=29$).}
\label{tab:ccpc_audit}
\end{table}

\begin{table}[!t]
\centering
{\small
\setlength{\tabcolsep}{1mm}
\begin{tabular*}{\columnwidth}{@{\extracolsep{\fill}}lccccc@{}}
\toprule
Systems/Judges & Equal & Access & Conf. & Mask-only & CCPC \\
\midrule
20/10 & 0.884 & \textbf{0.937} & 0.895 & 0.916 & 0.926 \\
41/10$^\dagger$ & 0.815 & \textbf{0.929} & 0.863 & \textbf{0.929} & 0.927 \\
41/17$^\dagger$ & 0.763 & 0.810 & 0.788 & 0.902 & \textbf{0.927} \\
\bottomrule
\end{tabular*}
}
\caption{Kendall $\tau$ by system/judge pool. Conf. means Confidence; $\dagger$ marks post-hoc tests. CCPC exceeds Equal and Confidence in the post-hoc 41-system test, and Access after constructed contamination.}
\label{tab:leaderboard}
\end{table}

The audit is selective: only Gemini-3.1-Pro and ASR+GPT-4.1 satisfy both acoustic selectivity and direction. Positive CCPC alone does not qualify the other direct-audio judges or ASR+GLM-5.2 because their directional LCBs are nonpositive. Reporting the largest text-only LCB makes its zero-weight conclusion conservative rather than an artifact of averaging across judges. Thus the weights reflect demonstrated acoustic use rather than nominal access or self-confidence. As an item-level external check, 14 screened annotators (relevant backgrounds, 1--5 rubric training) score 40 blinded original, masked, and fully ablated cases with mean inter-rater Spearman 0.821. CCPC recovers their ordering of representative direct-audio, digest, and text-only judges. The controlled probe judges in Figure~\ref{fig:probe} verify the implementation but do not enter the leaderboard weights.

\subsection{End-to-End Evaluation: Leaderboard Reweighting}
Leaderboard reweighting is the primary end-to-end test of the complete causal chain: whether frozen CCPC audit weights transfer to unseen system rankings across clean, expanded-system, and contaminated regimes.

\begin{figure*}[!t]
\centering
\includegraphics[width=0.87\textwidth]{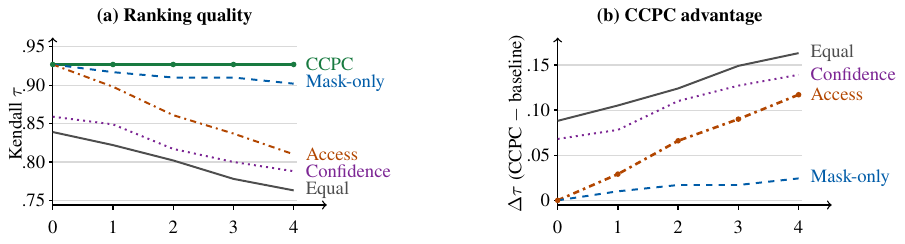}
\caption{Post-hoc constructed contamination on 41 systems. Anti-grounded judges reward unsupported detail. CCPC stays stable while other rules degrade; its Access advantage grows by 0.0295 per injected judge (95\% CI [0.0144, 0.0405]) and reaches 0.117 [0.066, 0.173] at dose four.}
\label{fig:ccpc_dose}
\end{figure*}

We evaluate 20 systems on 50 held-out items: three full-audio, three 8-second truncated-audio, eight ASR-cascade, and six text-only configurations from three vendors and eight base models. Ten judges score all outputs. Two audio-native models outside the panel and system pool are averaged as the model-consensus reference, and all $20\times10\times50$ cells are complete. Five audit-frozen rules are compared: Equal (uniform), Access (direct audio only), Confidence (verbalized), Mask-only (unsigned segment-mask variance), and CCPC (nuisance-subtracted and direction-filtered). Weighted system means are compared with the model-consensus reference by Kendall $\tau$ under paired bootstrap draws.

We first test transfer on the clean held-out pool. The first row of Table~\ref{tab:leaderboard} is the pre-specified primary comparison. All rules are near ceiling and recover every grounded-versus-text-only pair. CCPC reaches $\tau=0.926$ with audit-only weights, but all four paired baseline contrasts include zero. This establishes leakage-free transfer without claiming superiority on an already ordered panel.

To improve rank resolution without changing weights, we add 21 post-hoc systems using 1.5- or 3-second audio truncation, 15--60\% ASR word dropout, or short text hints. System pairs increase from 190 to 820 over 49 common items. CCPC then significantly exceeds Equal and Confidence while remaining tied with Access and Mask-only. Thus a confusable middle band exposes the benefit over uniform aggregation without manufacturing a new weight vector.

\begin{table}[t]
\centering
{\small
\setlength{\tabcolsep}{1mm}
\begin{tabular*}{\columnwidth}{@{\extracolsep{\fill}}lcc@{}}
\toprule
Contrast & $\Delta\tau$ & $p$ \\
\midrule
CCPC $-$ Equal & 0.163 & $<0.001$ \\
CCPC $-$ Access & 0.117 & $<0.001$ \\
CCPC $-$ Confidence & 0.139 & $<0.001$ \\
CCPC $-$ Mask-only & 0.024 & 0.093 \\
\bottomrule
\end{tabular*}
}
\caption{Rank-agreement comparison at constructed dose four, where $\Delta\tau=\tau_{\rm CCPC}-\tau_{\rm baseline}$. Shared paired-bootstrap tests resolve gains over Equal, Access, and Confidence, but not Mask-only.}
\label{tab:contamination_ci}
\end{table}

The final and most diagnostic regime breaks the access--reliability shortcut. Access and reliability coincide on the clean panel. We first add three controlled direct-audio variants to the 10-judge panel: truncated input, mismatched audio, and a fluency-only rubric. This 13-judge stress panel then receives one to four anti-grounded judges whose inverted rubric rewards unsupported detail. The dose order is fixed. Every injected judge fails the signed-response test and receives zero CCPC weight despite audio access and high confidence. Consequently, Figure~\ref{fig:ccpc_dose} keeps CCPC at $\tau=0.927$ while Access deteriorates monotonically. At dose four, Table~\ref{tab:contamination_ci} resolves the advantage over Equal, Access, and Confidence, but not Mask-only. This post-hoc construction tests the reweighting mechanism rather than the natural frequency of anti-grounded judges.

Additional controls reject simpler explanations. Frozen CCPC ranks in the 99.8th--100th percentile among random nonnegative weights summing to one. In split-half tests, its Kendall $\tau$ differs by 0.004 from reference-fitted weights evaluated on the opposite half. No audit-selected judge improves on the panel, and single-judge rules can fail under contamination. Together, these regimes support leakage-free transfer, separation in a harder pool, and robustness under the defined stress tests when access no longer implies reliability.

\section{Discussion}
CAG's evidence has three boundaries. $D_t$, TC, and ACG measure audio-conditioned dependence or proxy coverage rather than factual correctness; TPSD evidence concerns the pre-emptive gate, not every hallucination. CCPC assumes that segment masks remove relevant evidence more reliably than the 20 dB control changes task meaning. Leaderboard agreement uses a disjoint model-consensus reference, while expanded-system and contamination analyses are post-hoc stress tests. Within these bounds, agreement across generation, judge audit, and ranking tests indicates that the findings are not tied to one metric or setting.

\section{Conclusion}
Long-audio evaluation increasingly couples generative ALMs with LLM judges, yet fluent answers and stable scores do not ensure that either stage uses acoustic evidence. We characterize this pipeline-level failure as TPD and introduce CAG to make acoustic dependence measurable and actionable. CAG combines TPSD, which conditionally suppresses text-prior continuation during generation, with CCPC, which audits whether judges respond selectively and directionally to controlled acoustic perturbations. Audit-derived reliability then carries this evidence into system ranking.

Across models, languages, judge access modes, and ranking regimes, the experiments support the full path: TPSD preserves audio-conditioned dependence, CCPC separates grounded judges from audio-insensitive or nuisance-reactive ones, and frozen weights transfer to unseen systems without leaderboard-label leakage. Beyond a decoding rule or judge metric, CAG unifies diagnosis, intervention, and aggregation in long-audio evaluation. Future work will reduce shadow-pass overhead, develop perturbations targeting speaker identity, prosody, and localized events, and validate ranking references with broader human and multilingual evidence.

\section*{Acknowledgments}
This work is supported by the National Key R\&D Program of China under Grant No. 2024YFB2808802.

\bibliography{references}

\end{document}